\documentclass[sigplan,twocolumn,anonymous=false]{acmart}
\renewcommand\footnotetextcopyrightpermission[1]{}
\usepackage{xspace}
\usepackage{listings}
\usepackage{multirow}
\usepackage[bottom,flushmargin]{footmisc}
\definecolor{codeInk}{HTML}{243247}
\definecolor{codeKeyword}{HTML}{7952A5}
\definecolor{codeFunction}{HTML}{2463A6}
\definecolor{codeString}{HTML}{287D62}
\definecolor{codeComment}{HTML}{6B7C8F}
\definecolor{codeBackground}{HTML}{F5F7FA}
\definecolor{codeBorder}{HTML}{DCE3EC}
\definecolor{codeNumber}{HTML}{94A0AF}
\lstdefinestyle{pythonAlgorithm}{
  language=Python,
  basicstyle=\ttfamily\footnotesize\color{codeInk},
  keywordstyle=\bfseries\color{codeKeyword},
  keywordstyle=[2]\color{codeFunction},
  morekeywords=[2]{schedule,initialize,has_pending_work,apply_events,
    poll_events,publish_complete_packs,activate_packs,training_window,
    build_milp,freeze_issued,solve,usable,eligible_fifo,near_term,
    validate_and_reserve,start_capture,install_bandwidth,start_transfer,
    wait_for_event_or_wakeup},
  stringstyle=\color{codeString},
  commentstyle=\color{codeComment},
  backgroundcolor=\color{codeBackground},
  rulecolor=\color{codeBorder},
  showstringspaces=false,
  keepspaces=true,
  columns=fullflexible,
  tabsize=4,
  numbers=left,
  numberstyle=\ttfamily\scriptsize\color{codeNumber},
  numbersep=7pt,
  xleftmargin=1.8em,
  xrightmargin=3pt,
  frame=single,
  frameround=tttt,
  framesep=5pt,
  framerule=0.4pt,
  captionpos=t,
  breaklines=true,
  breakatwhitespace=true,
  aboveskip=\medskipamount,
  belowskip=\medskipamount
}

\AtBeginDocument{%
  }

\setcopyright{none}
\copyrightyear{2018}
\acmYear{2018}
\acmDOI{XXXXXXX.XXXXXXX}
\acmConference[Conference acronym 'XX]{Make sure to enter the correct
  conference title from your rights confirmation email}{June 03--05,
  2018}{Woodstock, NY}
\acmISBN{978-1-4503-XXXX-X/2018/06}

\newcommand{\sys}{Millrace\xspace}
\newcommand{\sysabbr}{MR\xspace}

\begin{document}

\title[\sys: Efficient Pipelined Training for Speculative Decoding]{\sys: Efficient Pipelined Training for Speculative Decoding}


\makeatletter
\if@ACM@anonymous
  \author{Anonymous Author(s)}
  \renewcommand{\shortauthors}{Anonymous Author(s)}
\else

\author{Si Shen}
\affiliation{%
  \institution{Nanjing University}
  \city{Nanjing}
  \country{China}}

\author{Chen Chen}
\affiliation{%
  \institution{Huawei Technologies Company Ltd.}
  \country{China}}

\author{Hao-Yuan He}
\affiliation{%
  \institution{Nanjing University}
  \city{Nanjing}
  \country{China}}

\author{Jiajie Huang}
\affiliation{%
  \institution{Nanjing University}
  \city{Nanjing}
  \country{China}}

\author{Pengfei Liu}
\affiliation{%
  \institution{Huawei Technologies Company Ltd.}
  \country{China}}

\author{Tingxuan Han}
\affiliation{%
  \institution{Nanjing University}
  \city{Nanjing}
  \country{China}}

\author{Jiaqi Zheng}
\authornote{Corresponding author: \href{mailto:jzheng@nju.edu.cn}{jzheng@nju.edu.cn}.}
\affiliation{%
  \institution{Nanjing University}
  \city{Nanjing}
  \country{China}}
\email{jzheng@nju.edu.cn}

\author{Runzhou Liu}
\affiliation{%
  \institution{Huawei Technologies Company Ltd.}
  \country{China}}

\author{Xinqi Li}
\affiliation{%
  \institution{Huawei Technologies Company Ltd.}
  \country{China}}

\author{Zhongzhe Hu}
\affiliation{%
  \institution{Huawei Technologies Company Ltd.}
  \country{China}}

\author{Zhenhua Dong}
\affiliation{%
  \institution{Huawei Technologies Company Ltd.}
  \country{China}}

\author{Guihai Chen}
\affiliation{%
  \institution{Nanjing University}
  \city{Nanjing}
  \country{China}}

\renewcommand{\shortauthors}{Shen et al.}

\renewcommand{\@mkauthors@iii}{%
  \gdef\@currentauthors{}%
  \global\setbox\mktitle@bx=\vbox{%
    \hsize=\textwidth
    \unvbox\mktitle@bx
    \vskip 7pt
    \begingroup
      \centering\normalfont
      \fontsize{11.5}{14}\selectfont
      \noindent
      Si Shen\textsuperscript{1}, Chen Chen\textsuperscript{2},
      Hao-Yuan He\textsuperscript{1}, Jiajie Huang\textsuperscript{1},
      Pengfei Liu\textsuperscript{2}, Tingxuan Han\textsuperscript{1}\\
      Jiaqi Zheng\textsuperscript{1,*}, Runzhou Liu\textsuperscript{2},
      Xinqi Li\textsuperscript{2}, Zhongzhe Hu\textsuperscript{2},
      Zhenhua Dong\textsuperscript{2}, Guihai Chen\textsuperscript{1}\par
      \vskip 5pt
      {\fontsize{10.5}{12.5}\selectfont\itshape
        \textsuperscript{1}Nanjing University\qquad
        \textsuperscript{2}Huawei Technologies Company Ltd.\par}
    \endgroup
    \vskip 5pt
  }%
}
\fi
\makeatother

\begin{abstract}
Speculative decoding accelerates large language model inference by using a smaller draft model to propose tokens for the larger model to verify in parallel.
Modern drafts learn from the larger model's intermediate features, making their training cost depend on how these features are prepared and delivered.
Storing all features for 250B tokens requires 7.68\,PB with a 92B model, yet preparing them during training can leave trainers waiting for complete inputs.
We present \sys, a streaming system based on the observation that record selections and reuse can be known before expensive feature computation.
Replaying the configured sampler ahead of execution exposes immediate demand and retention value while preserving its selections.
This lets the system prepare features for upcoming inputs and retain frequently reused features in fast memory, reducing repeated reads and recomputation.
An independent pool of high-bandwidth memory (HBM) Relay workers decouples shared features from producer buffers and delivers the required feature ranges into training inputs.
Using this demand, \sys chooses retention versus reconstruction, schedules contending operations jointly, and compares device partitions as training stages change.
For Qwen3-8B, \sys reduces the time spent on feature preparation and draft training by 40.5--57.6\% across 8K--32K compared with the fastest baseline.
A 4,432-step production run with a 92B feature producer demonstrates sustained draft training.
\end{abstract}




\maketitle
\fancyhead{}

\section{Introduction}
\label{sec:introduction}
\begin{figure*}[t]
  \centering
  \includegraphics[width=\textwidth]{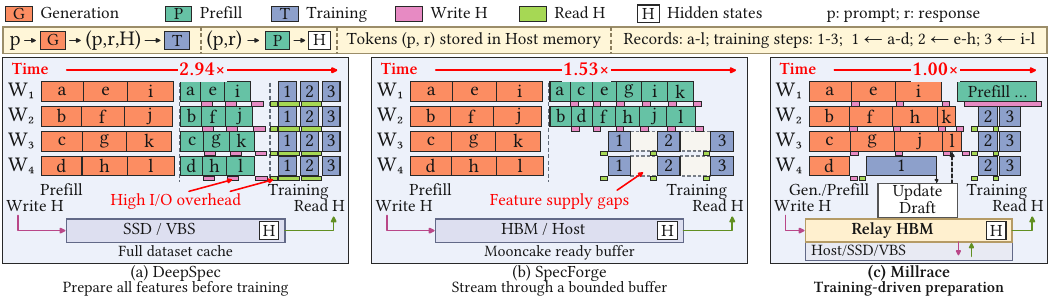}
  \par\vspace{-8pt} 
  \caption{
  Draft-training workflows.
  (a) DeepSpec stores all features before training, incurring substantial writes and reads.
  (b) SpecForge overlaps preparation and training through a bounded buffer but still experiences feature supply gaps.
  (c) \sys buffers features in Relay HBM for upcoming training inputs and feeds updated drafts back to generation.
  Letters denote records; numbers denote training steps.
  Red ratios are each system's estimated completion time divided by \sys's.
  }
  \Description{Three worker timelines compare DeepSpec, SpecForge, and \sys. Their red Time arrows give each system's completion time divided by \sys's completion time: 2.94, 1.53, and 1.00, respectively. Red High I/O overhead text in DeepSpec points upward to the pink Write and green Read blocks on the W4 timeline. Red Feature supply gaps text in SpecForge points to a gap between training steps. The single-line yellow header defines a through l as record labels and 1 through 3 as training steps, then maps records to each step. A boxed Update Draft callout below \sys's first training step points upward to Generation record l.}
  \label{fig:motivation-workflows}
  \vspace{-7pt} 
\end{figure*}

Speculative decoding accelerates a large language model, the \emph{target}, by verifying several tokens proposed by a smaller \emph{draft model} in one forward pass~\cite{stern2018blockwise,leviathan2023speculative,chen2023sampling}.
A better-matched draft increases the number of accepted candidates per verification~\cite{xia2024unlocking,zhou2024distillspec,miao2024specinfer}, reducing the target executions needed to generate a response.
Modern drafts such as EAGLE-3~\cite{li2025eagle3} and DSpark~\cite{cheng2026dspark} learn from intermediate target-layer outputs, or \emph{features}, so their training requires both target-side feature production and draft optimization.

Although the draft is small, supplying its training features requires large-model computation and movement of multi-layer tensors.
For prompt-only records, the target produces features while generating responses; existing prompt--response pairs skip generation but still require a full-sequence forward pass.
More data and longer sequences increase computation, while additional captured layers increase feature bytes per token~\cite{cheng2026dspark,li2025eagle3}.
Across our configurations, feature storage reaches 7.68\,PB and required storage read/write bandwidth reaches 165\,GB/s.
Retraining after target-model or draft-method updates repeats these costs~\cite{yang2025qwen3,deepseekai2024deepseekv3,liu2024osd}.
Existing workflows place feature preparation before or during draft optimization, with different consequences under this storage pressure.

\noindent(i) \emph{Coarse-grained stages.} Offline Training computes features for the full dataset before optimization and reads them back during training~\cite{deepspec2026} (Figure~\ref{fig:motivation-workflows}(a)).
Keeping this dataset across stages exceeds fast-memory capacity, forcing costly writes and reads through slower, high-capacity storage~\cite{gao2024cachedattention,liu2024cachegen}.
Passing only generated tokens between stages additionally requires another target-model pass to reconstruct discarded features~\cite{jain2020checkmate,kirisame2021dtr}.

\noindent(ii) \emph{Incomplete training inputs.} Online Training computes features on demand~\cite{speculators2026} or overlaps production and consumption through separate workers and a bounded buffer~\cite{li2026specforge,specforge2026streaming} (Figure~\ref{fig:motivation-workflows}(b)).
On-demand computation delays the current input; advance production hides this delay only if the buffer contains every segment needed next.
Because an input can combine several records~\cite{ding2024packing}, a large volume of buffered features does not guarantee a complete input.
A missing segment can stall its worker and delay others at synchronization~\cite{huang2019gpipe}.

Both workflows hinge on which features to prepare and which to retain in limited fast memory.
Our key observation is that record selections and reuse counts can be known before the expensive feature computation.
Running the training sampler ahead with the same seed and state reveals this demand; response lengths later determine the input layout.
Preparation can therefore follow upcoming consumption, while fast memory retains features that avoid more repeated reads or recomputation.
Buffer occupancy alone cannot express these priorities: an infrequently reused feature may be needed immediately, while a frequently reused one may not unblock the next input.
Complete inputs can enter training while later records are prepared, and improved drafts produced earlier can accelerate remaining response generation.

\noindent Exploiting this demand information raises three system challenges.
(1) \emph{Capacity and bandwidth.} High-bandwidth memory has limited capacity; slower tiers add traffic~\cite{sheng2023flexgen}, while direct delivery ties connections and buffers to producers and trainers.
Retained features compete with new inputs for space, and response lengths revealed after generation determine which segments must arrive together.
(2) \emph{Coordinating dependent operations.} Reads, writes, and transfers share bandwidth~\cite{murray2013naiad,agrawal2024sarathi,yu2022orca}, and buffers remain occupied until all dependent operations finish.
Completing one delivery may neither make an input ready nor free space for the next preparation.
(3) \emph{Adapting resource allocations.} Preparation, storage, and training share a fixed set of devices; longer inputs, improving drafts, and Generation completion change their balance~\cite{qiao2021pollux,subramanya2023sia}.
Reassignment must also repay initialization and training-state transfer costs~\cite{lian2025universal,wang2023gemini}.

We present \sys, a streaming system that organizes feature preparation and delivery around future training inputs (Figure~\ref{fig:motivation-workflows}(c)).
An independent \emph{Relay} pool aggregates accelerator high-bandwidth memory (HBM), with host memory and backing storage extending its capacity~\cite{qin2025mooncake} (\S\ref{sec:relay}).
Devices assigned to Relay forgo model computation, but shared retention of frequently used features reduces slower-tier traffic and target recomputation.
Separating feature lifetime from the producer lets it release output memory after delivery while multiple inputs reuse the same stored copy.
Data planning constructs inputs from selected records and actual lengths (\S\ref{sec:planning}); joint scheduling coordinates preparation, reads, writes, and delivery (\S\ref{sec:scheduling}).
Resource selection weighs Relay capacity against computation across stages, including switching costs, while updated drafts return to generation workers (\S\ref{sec:reconfiguration}).

We implement and deploy \sys in a production draft-training environment.
Our evaluation examines completion time, feature delivery, scheduling, and resource allocation, alongside sustained training with features from a 92B target.
The central question is whether reduced feature traffic and recomputation justify reserving devices for Relay.

\noindent Our contributions are summarized as follows:\par
\begingroup
\setlength{\parskip}{1pt}
\noindent\textbullet\enspace We show how future record selections and reuse counts guide feature preparation and retention under limited storage capacity while preserving sampling rules (\S\ref{sec:opportunity}).\par
\noindent\textbullet\enspace We design \sys around a distributed HBM Relay, coordinating input planning, shared feature delivery, scheduling, and resource allocation (\S\ref{sec:design}).\par
\noindent\textbullet\enspace We implement and deploy \sys in production; our best tested configurations reduce Qwen3-8B completion time by 40.5--57.6\% against the fastest evaluated baseline (\S\ref{sec:implementation}, \S\ref{sec:evaluation}).\par
\endgroup

\raggedbottom

\section{Background and Motivation}
\label{sec:background_motivation}
\subsection{Modern Draft Model Training}

Autoregressive decoding executes the full target model once per output token; speculative decoding verifies several draft tokens in one target forward pass~\cite{stern2018blockwise,leviathan2023speculative,chen2023sampling}.
Better agreement with the target increases accepted tokens per verification~\cite{xia2024unlocking}, with EAGLE-3 reporting up to \(6.5\times\) speedup over vanilla decoding~\cite{li2025eagle3}.
Modern drafts obtain this agreement by learning from intermediate target representations~\cite{li2024eagle,li2025eagle3}; DSpark, for example, uses token-level features from multiple target layers~\cite{cheng2026dspark}.
The cost of constructing a draft therefore includes supplying these target features as well as optimizing the smaller model.

A raw \emph{record}~$q$ contains a prompt $p_q$ alone or an existing prompt--response pair $(p_q,r_q)$.
Running the target model (\emph{Inference}) produces $(p_q,r_q,H_q)$, where $H_q$ holds the required multi-layer features.
For prompt-only records, it processes $p_q$ and generates $r_q$ autoregressively while collecting $H_q$ (\emph{Generation}).
For existing responses, a full-sequence forward pass extracts $H_q$ (\emph{Prefill}); it can also reconstruct discarded features from retained tokens.

Records and their aligned features are sliced and packed into \emph{training samples} $(x_j,U_j)$~\cite{ding2024packing}: $x_j$ can contain segments from several records, and $U_j$ holds the corresponding features.
A rank-local input is a microbatch of one or more such samples assigned to a data-parallel (DP) process, or rank.
The DSpark workflow used here constructs samples at successive 8K, 16K, and 32K sequence capacities ($1\mathrm{K}=1{,}024$ tokens).
Training consumes these inputs, keeping the target fixed and producing an updated draft~$D_{\phi'}$.
Equation~\eqref{eq:draft_training_workflow} summarizes this workflow.
\begin{equation}
\begin{aligned}
\{p_q \ \text{or}\ (p_q,r_q)\}
&\xrightarrow{\textsc{Inference}}
\{(p_q,r_q,H_q)\} \\
&\xrightarrow{\textsc{Slice/Pack}}
\{(x_j,U_j)\}
\xrightarrow{\textsc{Draft Train}}
D_{\phi'}.
\end{aligned}
\label{eq:draft_training_workflow}
\end{equation}

\subsection{Growing Cost of Modern Draft Training}
\label{sec:training_cost}

Target-model updates make draft training a recurring cost: a draft learns from the features of the model it accelerates and may need retraining when that model changes~\cite{li2025eagle3,cheng2026dspark}.
For example, Qwen2.5 followed Qwen2 by three months, Qwen3 followed seven months later, and Qwen3-2507 brought further updates~\cite{qwenreleases}.
Changes to the draft architecture or training method add further retraining demand.

Each run must also supply more features: EAGLE-3 uses roughly $8\times$ EAGLE's training data and combines multiple target layers~\cite{li2024eagle,li2025eagle3}, while the public Qwen3-4B DSpark recipe captures five intermediate layers~\cite{cheng2026dspark}.
More tokens increase target computation, and more captured layers increase bytes per token, amplifying the cost of both producing and moving training features.

\begin{figure}[t]
  \centering
  \includegraphics{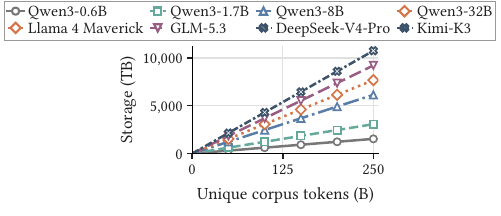}
  \par\vspace{-12pt} 
  \caption{Estimated hidden-state storage for eight target models, assuming three BF16 vectors per token.}
  \Description{Six linear storage-growth curves represent eight model configurations. Storage increases with corpus tokens; models with equal hidden widths share curves.}
  \label{fig:motivation-storage}
  \vspace{-8pt} 
\end{figure}

\emph{Offline Training} separates production from optimization by preparing a complete feature cache that training later reads without executing the target~\cite{deepspec2026}.
In Figure~\ref{fig:motivation-workflows}(a), DeepSpec retains only tokens after Generation, so Prefill reconstructs features for the full-dataset cache.
Figure~\ref{fig:motivation-storage} estimates tensor storage for eight models with three BF16 hidden-state vectors per token: 6.1--43.0\,TB per 1B unique corpus tokens and 1{,}536--10{,}752\,TB at 250B tokens.
With five intermediate layers plus the final hidden state, the openPangu2-92B~\cite{openpangu2026flash} configuration requires about 7.68\,PB at 250B tokens.
Each training step consumes only a fraction of this cache.

These caches exceed fast-memory capacity, forcing the offline pipeline's feature writes and reads through slower, high-capacity storage (Figure~\ref{fig:motivation-workflows}(a)).
For Qwen3-8B DSpark, sustaining 10-second global steps requires 82.47\,GB/s writes and equal reads, totaling 164.95\,GB/s of storage I/O.
Later epochs reuse the cache but continue to read the large feature tensors.

\emph{Online Training} reduces this storage burden by producing features as training proceeds.
SpecForge uses separate Prefill workers and a bounded HBM/host buffer to overlap preparation with Training~\cite{li2026specforge,specforge2026streaming}.
The benefit depends on supplying complete inputs: step~2 in Figure~\ref{fig:motivation-workflows}(b) still waits for records~$e$--$h$ despite the overlap.
How features are prepared and retained thus determines whether their volume becomes storage traffic or a runtime supply gap.

\subsection{Limitations of Existing Draft Training Pipelines}
\label{sec:pipeline_limitations}

Since fast memory cannot hold the full feature dataset, a pipeline must decide which features to keep between preparation and consumption.
Offline and online workflows organize this interval differently, leading to two limitations.

\noindent\textbf{Coarse-grained stage boundaries.} Dataset-level stages retain prepared features while the rest of the dataset is still being processed.
In Figure~\ref{fig:motivation-workflows}(a), DeepSpec's first step needs only records~$a$--$d$, yet waits for Generation and Prefill of all records, including~$e$--$l$.
This boundary turns the features needed by individual inputs into a dataset-wide storage requirement.
Because that cache exceeds fast memory, training depends on sustained writes and reads through slower storage.

Passing only tokens from Generation to feature preparation reduces storage during that interval but discards features already computed alongside the response.
Prefill must execute the target again and write the reconstructed features to the cache; retaining the original features instead extends their lifetime across the remaining preparation.
Dataset-level staging thus trades extra computation for longer retention, while both choices still incur full-cache storage I/O.

\noindent\textbf{Training stalls under online feature production.} Online production removes the full-cache boundary but makes each input depend on runtime feature availability.
With on-demand extraction, missing features are computed after records are selected, placing target execution before the input's forward and backward passes.
vLLM Speculators follows this order on a cache miss; its Hybrid mode retains the result for subsequent reuse~\cite{speculators2026}.

To hide this computation, SpecForge uses SGLang producers to run Prefill ahead, with Mooncake buffering completed features for streaming delivery~\cite{li2026specforge,specforge2026streaming,zheng2024sglang,qin2025mooncake}.
Capacity limits this lead, and inputs can span multiple records, so retaining useful features and completing the next input compete for the same space.
If preparation follows a different order, faster production can fill the buffer with records needed only by later inputs.
This consumes capacity without advancing the next step and reduces the space available to prepare its missing segments.
The missing~$e$--$h$ features for step~2 in Figure~\ref{fig:motivation-workflows}(b) illustrate why buffered data need not imply a ready input.
One missing segment can stall a Training worker; its peers then wait at gradient synchronization despite having complete inputs.
Avoiding these gaps requires aligning both preparation order and retention with the features that future inputs need together.

\subsection{Opportunity and Challenges}
\label{sec:opportunity}

Both preparation and retention can exploit training decisions made before feature computation.

\noindent\textbf{Opportunity: Predictable training consumption.} The sampling plan exposes record identities and reuse counts before target computation.
Replaying the configured sampler ahead of execution with the same seed and state preserves its selections and source proportions while exposing future uses.
Upcoming selections guide preparation, while reuse counts guide retention in limited memory.
Knowing a record's identity is sufficient to request its features, even though the byte ranges for final delivery must wait for its response length.

\begin{figure}[t]
  \centering
  \includegraphics[width=\columnwidth]{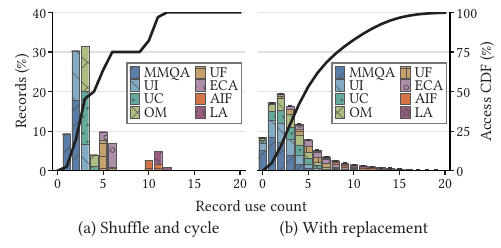}
  \par\vspace{-11pt} 
  \caption{Record reuse under (a) cyclic shuffle and (b) replacement sampling. Bars show record fractions; black curves show access CDFs.}
  \Description{Two closely spaced panels compare shuffle-and-cycle and replacement sampling with shared axes. The common record-percentage axis is shown on the outer left from zero to forty percent, the common access-CDF axis on the outer right from zero to one hundred percent, and one horizontal-axis title serves both panels. Each panel has an inset two-column dataset legend. Dataset-colored bars show record-use counts and black curves show cumulative accesses.}
  \label{fig:motivation-sampling}
  \vspace{-4pt} 
\end{figure}

In Figure~\ref{fig:motivation-sampling}(a), MetaMathQA records average 1.66 uses, compared with 11.23 for LMSYS Arena.\footnote{MMQA: MetaMathQA~\cite{yu2024metamath}; UI: UltraInteract~\cite{yuan2025ultrainteract}; UC: UltraChat~\cite{h4ultrachat}; OM: OrcaMath~\cite{microsoftorcamath}; UF: UltraFeedback~\cite{cui2024ultrafeedback}; ECA: Evol-CodeAlpaca~\cite{evolcodealpaca}; AIF: AutoIF~\cite{dong2025autoif}; LA: LMSYS Arena~\cite{chiang2024arena}.}
This difference arises because sources contribute comparable numbers of selections despite having different record populations.
Replacement sampling also produces different use counts within each source (Figure~\ref{fig:motivation-sampling}(b)).
Under comparable per-byte preparation costs, retaining frequently reused records avoids more repeated reads or target computation per byte of storage.
Access counts thus indicate avoided future work, whereas the next required records determine which preparation can advance training immediately.

Starting Training before Generation finishes also lets improved drafts accelerate the remaining responses.
Higher candidate acceptance can reduce target executions per output token while verification continues to capture training features.
Training can thus accelerate preparation of its later inputs, as discussed in \S\ref{sec:reconfiguration}.
Turning these opportunities into sustained training raises three challenges.

\noindent\textbf{Challenge 1: Balancing feature capacity and delivery bandwidth.} Large feature volumes require both storage space and fast delivery.
Producer HBM also serves model execution, leaving limited space for reusable features.
Retaining a feature for later inputs keeps its producer buffer occupied beyond the computation that created it.
Direct delivery requires connections and buffers registered for remote access between producers and trainers.
Node changes on either side therefore require updating the affected connections and buffer state.
Host and backing storage add capacity through slower paths; reconstruction consumes target computation, while dedicating devices to storage reduces compute capacity.

This limited capacity must hold retained features alongside new ones needed to complete upcoming inputs.
Actual response lengths, known only after generation, determine feature sizes and the segments packed together at each sequence-length stage.
Retaining frequently reused features saves repeated work but leaves less room for missing segments of the next input.
Thus, even a buffer full of useful features can block preparation before that input is complete.

\noindent\textbf{Challenge 2: Coordinating dependent operations.} Deciding where features reside does not ensure that complete inputs arrive on time.
Reconstruction, reads, writes, and transfers have dependencies and compete for shared bandwidth.
Reconstruction must complete before its output can be transferred to the input that needs it.
For a stored feature, a needed read can instead wait behind a long write on the same path, delaying delivery.

Execution order also determines when memory becomes available.
An output buffer remains occupied until its transfer completes, and a shared copy must remain until all dependent sends and required writes finish.
Completing one delivery therefore need not release space for subsequent preparation.
Preparation may then wait for buffers even when its compute worker is free.
One delayed segment can hold up an entire input and propagate the wait across synchronized training workers.
An operation's priority consequently depends on the inputs it enables and the space it releases, not simply on its own duration.

\noindent\textbf{Challenge 3: Adapting resource allocations over the training lifecycle.} Preparation, buffering, and training share a fixed device budget while their relative demands evolve.
When Training starts, it competes with ongoing Generation for devices.
Longer sequences change both feature volume and training consumption rates.
Improved drafts change Generation throughput, while the completion of Generation leaves only the reconstruction of missing features.
A partition balanced in one phase can therefore leave producers idle or trainers undersupplied in another.
For example, more Training devices can shorten local computation yet lengthen the wait for features produced by the smaller Inference pool.

Reassignment must also account for in-flight requests, features still being consumed, and training state.
Draining operations, redistributing state, and initializing new roles introduce delay.
With too little work remaining, the savings from a better balance cannot amortize these transition costs.

\begin{figure*}[t]
  \begin{minipage}[t]{\columnwidth}
  \vspace{0pt}
  \centering
  \includegraphics[width=\columnwidth]{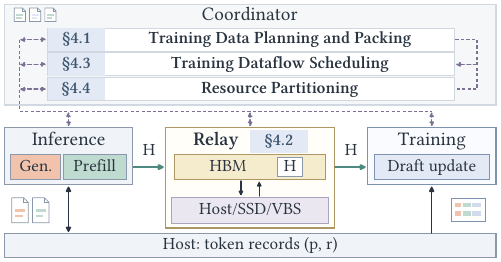}
  \par\vspace{-8pt} 
  \caption{\sys architecture. Solid arrows carry data; dashed arrows carry control messages and runtime feedback.}
  \Description{A Coordinator controls Inference, Relay, and Training pools. Features pass through Relay, while dashed arrows carry plans and feedback.}
  \label{fig:design_overview}
  \end{minipage}\hfill%
  \begin{minipage}[t]{\columnwidth}
  \vspace{0pt}
  \input{datastore/tex/motivation_reuse_aware_retention}
  \end{minipage}\par
  \vspace{-7pt} 
\end{figure*}

\section{\sys Overview}
\label{sec:overview}

\subsection{System Architecture}

\sys separates feature production, storage, and draft training into three worker pools, allowing features to serve later inputs while their producers continue computation (Figure~\ref{fig:design_overview}).
A Coordinator manages their execution; features move directly between workers, with only instructions and completion reports passing through the Coordinator.

\noindent\textbf{Inference workers.} Inference generates responses and captures target features for prompt-only records, or uses Prefill to extract or reconstruct features for existing responses.
It stores tokens in host memory and reports response lengths to the Coordinator, then releases its output buffer once features have reached Relay.

\noindent\textbf{Relay workers.} Relay keeps a shared feature copy for each retained record independently of any one training input, allowing several inputs to use it.
HBM across its accelerators provides high-bandwidth retention, with host memory, solid-state drives (SSDs), and virtual block storage (VBS) extending capacity.

\noindent\textbf{Training workers.} Training receives tokens from host memory and aligned features from Relay, updating only the draft once a complete input is ready.
Workers execute their assigned inputs in order and synchronize gradients before optimizer updates.
Completion reports advance the Coordinator's plan, while updated draft weights return to Inference for remaining response generation.

The Coordinator combines future record demand with stored features, unfinished reads, writes, and transfers, and worker availability.
It coordinates where the next input's features come from and when they arrive, together with how many devices each pool receives.

\subsection{\sys Workflow}

\noindent\textbf{Data planning and feature retention.} The Coordinator runs the configured sampler ahead to determine which records training will use and how often (\S\ref{sec:planning}).
Before feature computation, these counts and configured sequence lengths guide fast-memory allocation, prioritizing frequently used features while leaving space for new ones (\S\ref{sec:relay}).
At 10\,TB, this reuse-priority retention more than doubles read-byte coverage over random retention under both sampling schemes (Figure~\ref{fig:motivation-retention}), serving more future reads from the same storage capacity.

Once response lengths are known, the Coordinator balances token counts across workers and packs samples; a manifest~$M_b$ identifies the feature ranges needed by samples~$(x_j,U_j)$ in each input~$b$.
Features outside fast memory are read from SSD/VBS or reconstructed from saved tokens, balancing work across the storage and computation paths.
Relay delivers the required ranges directly into the packed inputs, sharing source records across deliveries.

\noindent\textbf{Dataflow scheduling.} The Coordinator jointly schedules computation, reads, writes, transfers, and Training to complete upcoming optimizer steps as early as possible (\S\ref{sec:scheduling}).
Independent dispatch can place a long write before an imminent read or leave a shared copy occupying space needed by the next input.
The planner therefore accounts for bandwidth, compute availability, and full buffer lifetimes when choosing execution order.
Each worker trains only after all required features arrive and its prior input finishes; transient copies remain allocated until all dependent sends and required writes complete.
Completion reports update available data and space for subsequent execution.

\noindent\textbf{Resource partitioning.} With a fixed set of devices, increasing Relay capacity leaves fewer devices for Inference and Training (\S\ref{sec:reconfiguration}).
Training overlaps remaining Generation after a reserve of completed responses and its first inputs are ready, reducing exposure to generation gaps.
New drafts take effect between requests when they improve throughput, changing the subsequent feature supply rate.
At Training startup, Generation completion, and sequence-length changes, the Coordinator compares projected completion times including draining, state movement, and role initialization.
After Generation, some Inference devices can move to Training while remaining producers reconstruct missing features.
Pool sizes remain fixed between these events.

\section{Design}
\label{sec:design}

\sys separates record demand from length-dependent input construction, then determines where features reside, when their preparation and delivery execute, and how devices are divided across training stages.
These decisions use the same future training demand to coordinate shared storage, input readiness, and compute capacity.

\subsection{Training Data Planning and Packing}
\label{sec:planning}

\begin{figure}[t]
\centering
\includegraphics[width=\columnwidth]{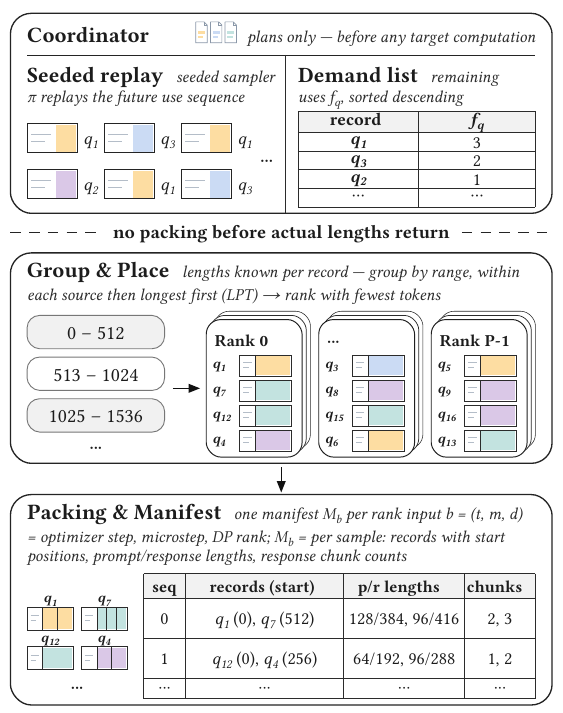}
  \par\vspace{-9pt} 
\caption{Training data planning and packing, from seeded record selection to rank-local input manifests.}
\Description{The Coordinator selects raw records, records their remaining uses, and assigns them to ranks. It packs record segments into training samples and builds one manifest per rank-local microbatch. Each table row describes one training sample and its constituent records.}
  \label{fig:design-plan-pack}
  \vspace{-8pt} 
\end{figure}

Preparing features ahead requires knowing future records; delivering them directly also requires knowing their positions in training inputs.
Sampling determines record identities before target computation, whereas response lengths become known after Generation and determine workload balance and layout.
The Coordinator therefore plans future uses first and constructs inputs from actual lengths later (Figure~\ref{fig:design-plan-pack}).

\begin{figure*}[t]
    \centering
    \includegraphics[width=\linewidth]{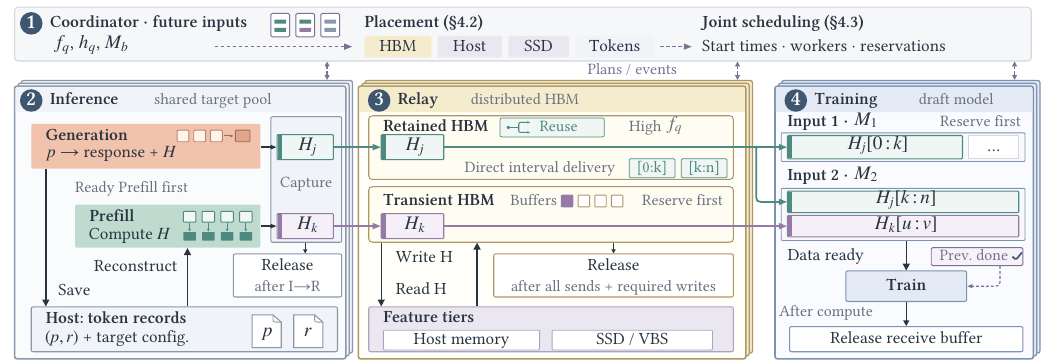}
  \par\vspace{-8pt} 
    \caption{Relay data paths and joint scheduling. Retained features are reused; transient buffers stage Prefill and read-back results. Dashed links carry plans and completion events.}
    \Description{Inference transfers features to retained or transient Relay HBM. Relay supplies final Training offsets, with explicit readiness, storage-release, and prior-computation dependencies.}
  \label{fig:relay_dataflow}
  \vspace{-7pt} 
\end{figure*}

\noindent\textbf{Determining future record uses.} The Coordinator runs the configured sampler ahead with the same source proportions, random seed, and state, exposing record selections without changing the sampling distribution or waiting for target computation.
For record~$q$, $f_q$ counts remaining selections of that record, rather than the training segments produced by splitting it.
Counts are available before responses return and do not increase when one selection spans several inputs.
These counts guide shared-feature retention in \S\ref{sec:relay} and decrease as the planned uses complete.

\noindent\textbf{Constructing training inputs.} Existing responses can be organized immediately; generated responses wait for actual lengths to determine packing boundaries and feature offsets.
Within each source, the Coordinator groups records by length and assigns longer records first to the data-parallel rank with the fewest accumulated tokens, following longest processing time first (LPT)~\cite{graham1969bounds}.
Token count estimates processing work, balancing loads that an equal record count would leave uneven.
Each rank interleaves sources under the configured rules and packs records at the current 8K, 16K, or 32K capacity to reduce unused sequence space.
Responses are divided into contiguous training chunks according to the training configuration, recording chunk counts and interval boundaries to preserve feature alignment.

For each rank-local input~$b$, a manifest~$M_b$ maps its samples~$(x_j,U_j)$ to source-record feature ranges and their destination offsets.
Several manifests can reference one source copy, separating record-level placement from input-level delivery.
\S\ref{sec:relay} plans placement using configured lengths and uses~$M_b$ to locate deliveries; \S\ref{sec:scheduling} determines when those deliveries execute.

\subsection{Scalable High-Bandwidth Relay}
\label{sec:relay}

Retaining features at producers keeps their output buffers and delivery connections tied to later training inputs.
\sys therefore places an independent Relay pool of registered HBM buffers between Inference and Training.
The two compute pools connect to Relay separately, reusing connections across feature deliveries.
The extra hop preserves high-bandwidth delivery through direct HBM-to-HBM transfers on both legs, which can overlap model computation.
Relay HBM capacity scales independently of either compute pool, with host and backing storage extending capacity.
Relay devices forgo model execution; \S\ref{sec:reconfiguration} weighs this cost against reduced storage traffic and recomputation.

\noindent\textbf{Shared features and direct delivery.} Relay retains one copy~$H_q$ per retained record for use across training inputs.
In Figure~\ref{fig:relay_dataflow}, Inference transfers~$H_j$ to Relay and releases its output; Inputs~1 and~2 read different ranges of that copy into their final buffers.
Manifest offsets map these ranges to final receive positions, avoiding per-input repacking and duplicate source caches.
Retained features share HBM with transient copies from production, read-back, and reconstruction.

Input~2's missing~$H_k$ can be read from a slower tier or reconstructed by Prefill from complete tokens~$(p_k,r_k)$ and the target configuration in host memory.
Both paths stage their result in Relay for the current input and other referencing inputs.
New features assigned to host memory or backing storage can serve inputs while being written out, provided their source copy survives every dependent use.

\begin{figure}[t]
\centering
\includegraphics[width=\columnwidth]{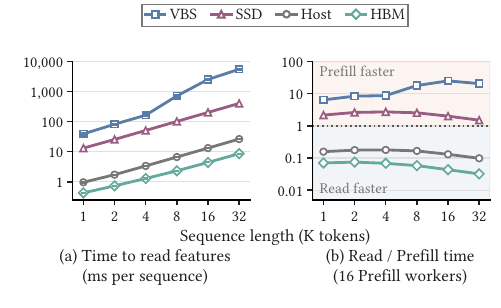}
  \par\vspace{-16pt} 
\caption{Read-back versus Prefill with 16 workers. Ratios above one in (b) favor Prefill. SSD and multiworker timings are estimates.}
\Description{Two panels compare feature reading across VBS, SSD, Host, and HBM, and show each read time relative to Prefill with sixteen workers.}
  \label{fig:motivation-preparation}
  \vspace{-9pt} 
\end{figure}

\noindent\textbf{Reuse-aware placement.} HBM and host reads are faster than the 16-worker Prefill estimate, while SSD and VBS reads are slower across the tested lengths (Figure~\ref{fig:motivation-preparation}).
This favors fast-memory retention for frequently reused features; Appendix~\ref{app:feature-path-measurements} details the measurement and scaling assumptions.
Initial allocation size~$h_q$ comes from configured sequence length and tensor format, and reconstruction cost~$c_q$ comes from profiling.
Records are considered for HBM and then host memory in decreasing~$f_q$, breaking ties by higher~$c_q/h_q$.
Under size-proportional service costs, $f_q$ estimates repeated work avoided per retained byte.
Allocations deduct transient reservations, runtime reserves, and fixed occupancy; Relay locations account for both Inference-to-Relay and Relay-to-Training link loads.

Backing storage and Prefill can supply the remaining features in parallel, so allocation balances their projected service loads.
For remaining records~$q_1,\ldots,q_n$ in reuse order, the Coordinator stores an integer-length prefix of~$k$ records and reconstructs the suffix.
Let~$d_q$ and~$e_q$ be their cumulative storage and reconstruction service times over planned accesses, and~$Z$ the available backing capacity.
The selected prefix minimizes the larger path load subject to capacity:
\begin{equation}
\begin{aligned}
k_S^*\in\arg\min_{k\in\{0,\ldots,n\}}\;&
\max\!\left\{\sum_{u=1}^{k}d_{q_u},\sum_{u=k+1}^{n}e_{q_u}\right\}\\
\text{subject to }&\sum_{u=1}^{k}h_{q_u}\le Z.
\end{aligned}
\label{eq:ssd_balance}
\end{equation}
Storage time includes required writes and future reads; reconstruction time includes repeated Prefill executions.
Appendix~\ref{app:storage-allocation} gives the discrete solution within this reuse order and its uniform-cost approximation.

Execution follows this placement plan within the current device partition; actual lengths finalize delivery intervals in~$M_b$.
Retained copies stay in place while~$f_q>0$ and are reclaimed only after both planned uses and outstanding reads, sends, and writes finish.

\subsection{Training Dataflow Scheduling}
\label{sec:scheduling}

Placement determines feature sources, but starting each available operation immediately need not supply complete training inputs earliest.
A long write can block an imminent read, while an unfinished send can occupy the space that read needs.
Input~2 in Figure~\ref{fig:relay_dataflow} needs both~$H_j$ and~$H_k$, so the scheduling objective must reflect complete inputs and optimizer steps.

\noindent\textbf{From manifests to training dependencies.} The Coordinator's Dataflow Planner builds a task graph from~$M_b$ and the placement plan, representing each shared read-back or Prefill once and linking it to all dependent sends.
Reconstruction requires Prefill followed by Inference-to-Relay and Relay-to-Training transfers; stored copies use read-back or direct delivery instead.
For input~$b$, data readiness is $R_b=\max_{e\in\mathcal E_b}C_e$, where~$\mathcal E_b$ contains required sends and~$C_e$ their completion times; execution also respects rank-local order and gradient synchronization.
Writes and sends both depend on an available source copy but may overlap when resources permit.

\noindent\textbf{Joint scheduling under resource constraints.} Each round includes up to~$H$ optimizer steps with available manifests and in-progress work sharing their resources.
A mixed-integer linear program (MILP) uses profiled costs to choose start times and a reachable Prefill worker for each reconstruction.
It minimizes final-step completion time~$T_{\mathrm{last}}$ while constraining every device's live allocations:
\begin{equation}
\begin{aligned}
\min\quad&T_{\mathrm{last}}\\
\text{subject to }\quad&\sum_{c\in\mathcal C_v}m_c y_{c,j}\le K_v
\quad\forall v,j.
\end{aligned}
\label{eq:planner-core}
\end{equation}
Here~$\mathcal C_v$ contains device~$v$'s allocations, $m_c$ is their size, $y_{c,j}$ is one while allocation~$c$ occupies slot~$j$ and zero otherwise, and~$K_v$ excludes model memory and fixed allocations.
Additional constraints enforce dependencies, Inference concurrency, storage and copy-channel limits, and non-preemptive transfers on shared links.
Transfers on disjoint paths may overlap; Appendix~\ref{app:milp-formulation} gives the full formulation.

Each allocation remains occupied from reservation through its last required use; Relay counts retained and transient copies against the same HBM pool.
Inference keeps its output through Relay transfer, transient Relay copies survive all dependent sends and writes, and Training keeps receive buffers through computation.
Thus, delivering~$H_k$ to Input~2 does not free its source space if a required write remains unfinished.
The planner can reserve a channel for an imminent read, then overlap the write with subsequent Training.
Required writes remain scheduled and retain their source space even when they finish after~$T_{\mathrm{last}}$.

\noindent\textbf{Rolling execution.} Worker completion reports update feature locations, input readiness, and resource occupancy through the dashed links in Figure~\ref{fig:relay_dataflow}.
The Coordinator batches reports, fixes running work and committed queues, and replans within a time budget from the previous feasible solution, committing only near-term operations.
The runtime dispatches only dependency-satisfied operations with reserved resources and releases those resources on actual completion.
Without a new feasible solution, it continues the previous plan while feasible, then falls back to ready tasks with reservable resources serving the earliest inputs (Appendix~\ref{app:planner-execution}).
Generation and Prefill share Inference under \S\ref{sec:reconfiguration}'s priority rule; returned lengths finalize manifests, and reconfiguration supplies new capacities for later rounds.

\subsection{Resource Partitioning}
\label{sec:reconfiguration}

\begin{figure}[t]
  \centering
  \includegraphics[width=\columnwidth]{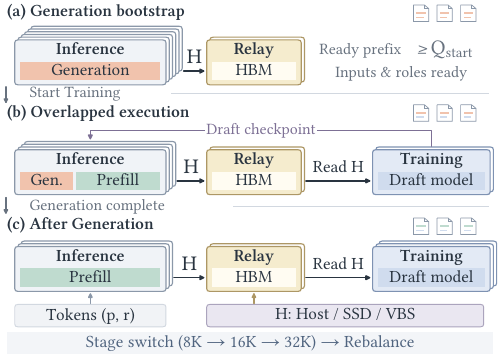}
  \par\vspace{-8pt} 
  \caption{Resource allocation before, during, and after Generation. Training startup, Generation completion, and sequence-length stage switches each trigger partition selection.}
  \Description{Training starts at the completed-prefix threshold once inputs and roles are ready. During overlap, draft checkpoints feed back to Inference. Generation completion moves some Inference devices to Training while retaining Prefill reconstruction. These two transitions and the length-stage switches along the bottom row each trigger resource-partition selection.}
  \label{fig:reconfiguration}
  \vspace{-8pt} 
\end{figure}

More Training workers reduce local computation but leave fewer devices for feature supply and retention, requiring the three pools to be partitioned jointly.
Their relative demands change at Training startup, Generation completion, and sequence-length transitions, when \sys reevaluates partitions (Figure~\ref{fig:reconfiguration}).

\noindent\textbf{Training startup and draft feedback.} Starting Training too early exposes it to Generation supply gaps during overlap.
In Figure~\ref{fig:reconfiguration}(a), the ready prefix~$Q_0$ counts consecutively completed responses in the pre-selected record order after first-occurrence deduplication.
For a candidate partition, $G(t)$ projects additional completed prefix records after startup, while~$C(t)$ is the furthest record position Training needs by~$t$.
The startup reserve covers the largest projected gap over remaining Generation time~$T_G$:
\begin{equation}
Q_{\mathrm{start}}=\left\lceil\max_{0\le t\le T_G}
[C(t)-G(t)]_+\right\rceil.
\label{eq:startup}
\end{equation}
Here~$[x]_+=\max(0,x)$; launch requires $Q_0\ge Q_{\mathrm{start}}$, complete first inputs, and initialized workers.
Supply estimates include Prefill's share of Inference and are updated as lengths finalize layouts (Appendix~\ref{app:training-startup}).

\begin{figure}[htbp]
  \centering
  \includegraphics{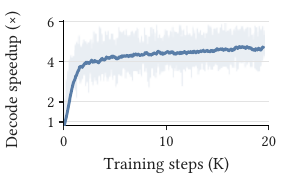}
  \par\vspace{-8pt} 
  \caption{Estimated decode speedup over autoregressive decoding during draft training. Solid: smoothed trend; faint: unsmoothed estimates.}
  \Description{Estimated decode speedup rises during training; a dark smoothed curve is overlaid on the unsmoothed acceptance-derived trace.}
  \label{fig:motivation-acceptance}
  \vspace{-8pt} 
\end{figure}

During overlap (Figure~\ref{fig:reconfiguration}(b)), available Inference capacity serves ready Prefill tasks before new Generation requests.
Improved drafts can reduce target executions per output token; Figure~\ref{fig:motivation-acceptance} estimates this effect from mean accepted draft tokens~$a$ and decoding round costs:
\begin{equation}
S(a)=\frac{t_{\mathrm{AR}}}{t_{\mathrm{spec}}}(a+1).
\label{eq:draft-speedup-estimate}
\end{equation}
Here~$t_{\mathrm{AR}}$ and~$t_{\mathrm{spec}}$ are autoregressive and speculative round times, and~$a+1$ includes the verification round's extra token (Appendix~\ref{app:draft-throughput}).
The runtime adopts a new draft checkpoint when it improves throughput after accounting for proposal, verification, feature capture, and publication.
Updates take effect between requests, and observed throughput refreshes the supply profiles used in partition selection.
After Generation completes (Figure~\ref{fig:reconfiguration}(c)), some Inference devices move to Training while remaining workers reconstruct missing features.

\noindent\textbf{Selecting and applying a partition.} A partition~$\Theta=(n_I,n_R,n_T)$ satisfies $n_I+n_R+n_T=N$, model-parallelism and memory requirements, and Relay-capacity constraints.
Each candidate estimates preparation, delivery, and training for the same future record uses, giving completion time~$\widehat T_e(\Theta)$ at event~$e$.
The selected partition minimizes
\begin{equation}
J_e(\Theta)=\widehat T_e(\Theta)+C_{\mathrm{sw}}(\Theta_e,\Theta),
\label{eq:reconfig_cost}
\end{equation}
where~$\Theta_e$ is the current partition and~$C_{\mathrm{sw}}$ counts additional draining, Training-state redistribution, and role-initialization delays beyond~$\widehat T_e$; retaining~$\Theta_e$ has no switching cost.
Affected workers finish pending work, active Training checkpoints at an optimizer-step boundary, and uncommitted inputs are repacked for the new Training size.
Global batch size and update rules are preserved, and pool sizes remain fixed between events (Appendix~\ref{app:resource-partitioning}).

\section{Implementation}
\label{sec:implementation}

We deploy \sys on 32 compute nodes in a CloudMatrix384 production environment~\cite{zuo2025cloudmatrix}, each with eight dual-die Ascend 910C chips (16 NPU dies).
The deployed runtime integrates demand planning, tiered feature storage, joint scheduling, and online role reconfiguration.
Target execution uses vLLM~\cite{kwon2023vllm} with OmniInfer~\cite{wang2025omniinfer}, while PyTorch~\cite{paszke2019pytorch} runs distributed diffusion-based multi-token prediction (MTP) training.
Monarch~\cite{monarchdocs} manages the Inference, Relay, and Training workers and their remote procedure calls.

The Coordinator tracks manifests, record identifiers, buffer versions, and reader leases to prevent overwriting features still in use.
Completion reports update buffer occupancy and dispatch decisions; resource changes preserve Training state at optimizer-step boundaries.

Target features are captured as token-major BF16 tensors; Relay registers reusable HBM buffers with Ascend HIXL~\cite{hixldocs} for RDMA over Converged Ethernet (RoCE) transfers.
Manifest offsets map shared source ranges directly into final packed inputs, allowing multiple inputs to reuse one feature copy.
Buffers are reclaimed asynchronously after their planned uses and pending accesses finish; Appendix~\ref{app:implementation-evaluation} lists runtime settings.

\setcounter{topnumber}{1}
\section{Evaluation}
\label{sec:evaluation}

We evaluate whether organizing feature supply around future input demand reduces draft-training completion time under a fixed device budget.

\subsection{Experimental Setup}
\label{sec:eval-setup}

\noindent\textbf{Platform and workload.} We reproduce the production workflow on one node with 16 Ascend 910C NPU dies, treated as schedulable devices, using a DSpark draft~\cite{cheng2026dspark} for Qwen3-8B~\cite{yang2025qwen3}.
The comparison covers 100 optimizer steps at global batch size (GBS) 16 and sequence length 8K, 16K, or 32K.

\noindent\textbf{Baselines.} We compare SpecForge's streaming pipeline~\cite{li2026specforge,specforge2026streaming}, DeepSpec's cache-then-train workflow~\cite{deepspec2026}, and vLLM Speculators (vLLM-Spec)~\cite{speculators2026}.
SpecForge and vLLM-Spec use 12/4 and 8/8 Inference/Training splits; DeepSpec trains with data parallelism across 16 devices after cache preparation.
For \sys, we report the best completion time among five tested partitions per length, retaining I10/R2/T4 as a fixed control.
I/R/T denote Inference/Relay/Training device counts.

\noindent\textbf{Measurements.} End-to-end, Relay, and resource-partition results use 16-device runs; the scheduling study uses simulation, and selected results are extrapolated from sampled measurements.
Prompt-only comparisons add a common Generation cost; stage-wise totals combine independent fixed-partition runs without switching time.
The hardware analyses share the same fifteen \sys runs; scheduling sweeps use three paired seeds.
Each system retains its native workflow timing boundary.
Training-side profiles separate Computing, Wait \& overhead, and Outside loop; Appendix~\ref{app:implementation-evaluation} details the measurement protocols and counter definitions.

\subsection{End-to-End Performance}
\label{sec:eval-e2e}

\begin{figure}[t]
  \centering
  \includegraphics[width=\columnwidth]{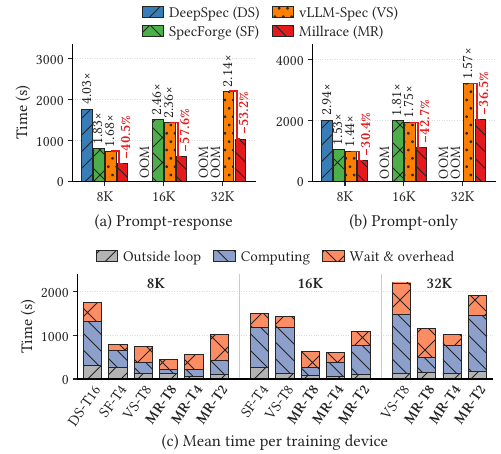}
  \par\vspace{-8pt} 
  \caption{Draft-training completion time: (a) existing prompt--response pairs; (b) prompt-only inputs; (c) Training-side time breakdown. Ratios divide baseline time by \sys time; red percentages show savings over the fastest baseline.}
  \Description{Four systems are compared across prompt-response and prompt-only panels. The upper panels show speedup ratios
  and mark failed configurations. Red brackets connect the fastest successful
  baseline and \sys bar heights in both upper panels; adjacent red percentages
  show the time reduction.
  The compact lower panel contains fifteen
  vertical stacked bars in seconds, grouped by sequence length.
  Every length includes bold \sys T8, T4, and T2 labels, alongside
  successful baselines. Gray Outside loop is at the bottom, blue Computing
  in the middle, and orange Wait and overhead at the top.
  \sys uses means across Training devices; baselines retain their
  representative timing records described in the evaluation. Each total equals job completion time.
  Failed configurations are omitted.}
  \label{fig:eval-e2e}
  \vspace{-7pt} 
\end{figure}

\noindent\textbf{Overall performance.} \sys consistently reduces draft-training completion time, saving 40.5--57.6\% over the fastest evaluated baseline, vLLM-Spec, across 8K--32K (Figure~\ref{fig:eval-e2e}(a)).
At 32K, \sys remains feasible alongside vLLM-Spec, while DeepSpec and SpecForge run out of memory under the tested configurations.
The advantage extends beyond draft computation to when the required features become available for training.
In the offline workflow, cache materialization precedes optimization, costing DeepSpec 234.5\,s at 8K.
\sys instead prepares upcoming inputs first, overlaps Training with further preparation, and delivers shared features through Relay directly into the Training layout (\S\ref{sec:relay}).

For online workflows, overlap is effective only while producers keep pace with Training demand.
At fixed I10/R2/T4, \sys's data wait per Training device falls from 313.7 to 170.2\,s between 8K and 16K, showing that larger features need not increase exposed waiting.
This waiting depends on the relative rates of preparation and consumption and their overlap with delivery, rather than feature bytes alone.
Figure~\ref{fig:eval-e2e}(c) further shows that adding Training devices reduces Computing time but can lengthen the job.
Eight Training devices compute faster than four at every length, yet finish later at 16K and 32K.
With fewer devices left for preparation and storage, input supply can fall behind the faster Training workers, offsetting the compute saving.
The resulting tradeoff calls for balancing the three worker pools, as examined in \S\ref{sec:eval-resources}.

\noindent\textbf{Prompt-only training.} The savings over the fastest baseline remain 30.4--42.7\% in Figure~\ref{fig:eval-e2e}(b), below those with existing responses.
Response generation adds work common to the compared workflows, diluting the relative benefit of faster feature preparation and training.
The absolute time saved by the shorter prompt--response workflow remains, but accounts for a smaller fraction of the combined completion time.
At 32K, Generation accounts for nearly half of \sys's completion time.

\subsection{Relay Efficiency}
\label{sec:eval-relay}

\begin{figure}[t]
  \centering
  \includegraphics[width=\columnwidth]{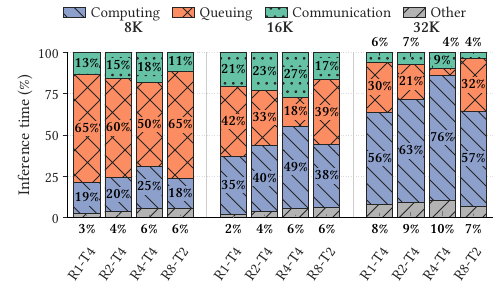}
  \par\vspace{-14pt} 
  \caption{Inference time distribution across Relay/Training partitions at three sequence lengths.}
  \Description{Twelve 100-percent stacked bars compare R1-T4, R2-T4,
  R4-T4, and R8-T2 at 8K, 16K, and 32K. Gray Other is at the bottom;
  Computing, Queuing, and Communication complete each stack.}
  \label{fig:eval-relay}
  \vspace{-4pt} 
\end{figure}

\noindent\textbf{Producer backpressure.} Relay changes producer backpressure by providing independent space for completed features.
With four Training devices (Figure~\ref{fig:eval-relay}), increasing Relay from one to four reduces the 32K Queuing share from 30.3\% to 4.1\%.
Computing rises from 56.0\% to 76.0\%, as the remaining producers spend less time waiting to hand off their outputs.
Both partitions nevertheless finish near 1,032\,s: the larger buffer frees producers from waiting while also occupying devices that could produce features.
The improved producer time distribution therefore does not translate directly into a higher pipeline throughput.
Communication remains below 10\% at 32K across all four partitions, while Queuing varies much more widely.
Evaluating Relay therefore requires separating time spent moving features from time spent waiting for an opportunity to deliver them.

Expanding Relay further can restore the very backpressure it initially relieved.
With eight Relay devices and only two Training devices, the 32K Queuing share returns to 32.2\%.
More features can be buffered, but slower Training consumption keeps them resident longer.
At 8K, producers still spend about half their time queuing with four Relay devices, indicating that capacity alone cannot resolve a mismatch between production and consumption rates.
Relay sizing must support input consumption rather than minimize producer queuing in isolation.

\begin{table}[b]
  \centering
  \caption{Training-step latency and prefetch readiness with I7/R1/T8.}
  \label{tab:relay-training}
  \vspace{-5pt} 
  \begingroup
  \fontsize{8}{9.6}\selectfont
  \setlength{\tabcolsep}{1.8pt}
  \renewcommand{\arraystretch}{1.12}
\begin{tabular*}{\columnwidth}{@{\extracolsep{\fill}}lrrrcc@{}}
\toprule
\multirow{2}{*}[-2.5pt]{\shortstack[l]{\strut Sequence length\\[-3pt]\strut(tokens)}} & \multicolumn{3}{c}{Step time (s)} & \multirow{2}{*}[-2.5pt]{\shortstack{\strut Prefetch hit rate\\[-3pt]\strut(\%)}} & \multirow{2}{*}[-2.5pt]{\shortstack{\strut Buffer capacity\\[-3pt]\strut(inputs/device)}} \\
\cmidrule(lr){2-4}
 & Mean & Steady & P95 & & \\
\midrule
8K & 3.089 & 2.915 & 2.880 & 93.6 & 204 \\
16K & 5.426 & 5.429 & 7.370 & 58.3 & 102 \\
32K & 10.078 & 10.165 & 13.300 & 43.9 & 55 \\
\bottomrule
\end{tabular*}

  \endgroup
  \par\vspace{-7pt} 
\end{table}

\noindent\textbf{Training readiness.} Longer inputs also reduce how far a fixed Relay capacity can prepare ahead.
From 8K to 32K, Table~\ref{tab:relay-training} shows capacity falling from 204 to 55 complete inputs per Relay and prefetch hit from 93.6\% to 43.9\%.
Steady-state time per token remains around 0.31--0.36\,ms, so a similar elapsed step cost per token can conceal this loss of prefetch coverage.
Buffer adequacy must therefore be assessed against the upcoming Training inputs, whose size determines how much useful preparation fits in memory.

\subsection{Dataflow Planner Efficiency}
\label{sec:eval-planner}

\noindent\textbf{Scheduling under contention.} A crucial conflict arises when a long write is ready before an urgent read.
Greedy dispatch starts the non-preemptive write immediately; if an earlier send later releases staging space for the read, the storage channel remains occupied.
Ranking ready operations by shortest-processing-time (SPT) or training-input-priority (TIP) cannot undo a write already in progress.
While these rules improve the order of ready work, neither accounts for reads awaiting space release.

\sys accounts for pending space releases and upcoming read demands, briefly reserving the channel to serve the read first.
It then overlaps subsequent writes with Training, translating data dependencies and buffer lifetimes into an earlier start for the next input (\S\ref{sec:scheduling}).
Required persistent writes still complete but are placed where they interfere less with near-term Training.
This reduces completion time by 27.2--27.3\% over FIFO and 13.2--13.3\% over SPT/TIP across 8K--32K.
With inputs, placements, and resources held fixed, the 95.6\% reduction in Training wait at 8K locates the benefit in earlier input delivery.
As this conflict recurs, the benefit persists beyond the first batch.

\begin{figure}[t]
  \centering
  \includegraphics[width=\columnwidth]{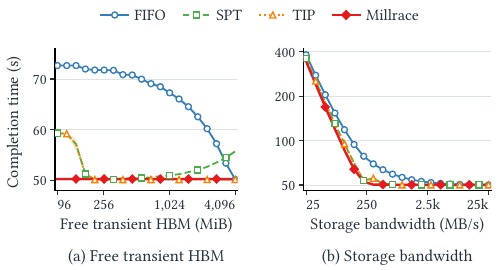}
  \par\vspace{-8pt} 
  \caption{Planner completion time versus (a) free transient HBM and (b) storage bandwidth.}
  \Description{Two single-column panels compare FIFO, shortest processing time,
  training-input priority, and the \sys MILP planner. More transient space
  gradually closes FIFO's gap to the planner; higher storage bandwidth
  eventually makes all strategies reach the training-time floor.}
  \label{fig:planner-sensitivity}
  \vspace{-4pt} 
\end{figure}

\noindent\textbf{Capacity and bandwidth.} Figure~\ref{fig:planner-sensitivity}(a) shows that scheduling can relieve part of the demand for transient space.
\sys stays near the 50\,s execution floor with 96\,MiB of free transient HBM, whereas FIFO approaches it only at 4\,GiB.
Ordering transfers around their next use releases and reuses staging space sooner; FIFO relies on a larger buffer to absorb the consequences of its ordering.
At larger capacities, SPT moves back above the floor: among the additional ready reads, shorter ones needed later can precede those required by the next input.
More available space helps only when the dispatch order converts it into earlier Training progress.
TIP approaches \sys with a modest increase in space, showing that prioritizing the current input becomes effective once extra space allows the needed reads to become ready earlier.

Figure~\ref{fig:planner-sensitivity}(b) places the largest scheduling gain where both transfer and Training affect progress, reaching a 32.7\% reduction over FIFO.
At low bandwidth, unavoidable storage traffic dominates; at high bandwidth, transfers cease to delay Training and the strategies converge.
Capacity changes which operations can become ready together, whereas bandwidth changes how long each required transfer occupies the path.
This explains why planning largely removes the capacity penalty in panel~(a), yet cannot eliminate the steep rise at low bandwidth in panel~(b).
Between these extremes, execution order determines how much transfer work overlaps Training, leaving room for lookahead to improve completion time.
Mean planning time is 0.16--0.20\,s per solve, small relative to execution windows of roughly 50\,s or longer.
Reported completion times include exposed planning overhead.

\subsection{Resource Allocation across Training Stages}
\label{sec:eval-resources}

\begin{figure}[t]
  \centering
  \includegraphics[width=\columnwidth]{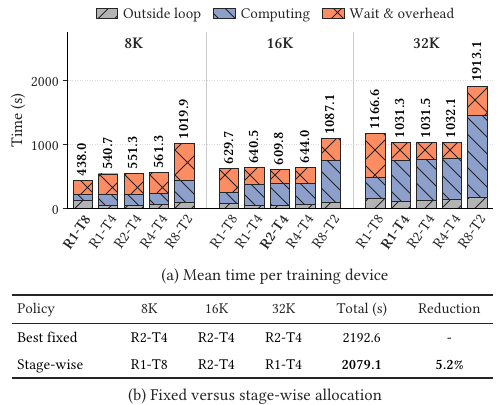}
  \par\vspace{-6pt} 
  \caption{Resource allocation across training stages: (a) Training-side time for each partition; (b) total completion time with fixed and stage-wise partitions.}
  \Description{Panel a has fifteen vertical stacked bars grouped into
  8K, 16K, and 32K. Gray Outside loop, blue Computing, and orange Wait and
  overhead use mean Training-device counters and sum to each labeled job
  completion time in seconds. Panel b compares the
  best fixed R2-T4 partition with stage-wise R1-T8, R2-T4, and R1-T4:
  2192.6 versus 2079.1 seconds, a difference of 5.2 percent.}
  \label{fig:eval-resources}
  \vspace{-7pt} 
\end{figure}

The preferred partition changes with sequence length because accelerating Training also removes resources from feature supply.
Figure~\ref{fig:eval-resources}(a) shows that eight Training devices finish 8K 20.6\% sooner than the fixed control with four; longer inputs favor four Training devices.
At 32K, using eight Training devices saves 318.5\,s of Computing but adds 424.0\,s of Wait \& overhead.
The increase includes 183.4\,s of data waiting and 241.3\,s of synchronization, with a small reduction in the remaining overhead.
Additional Training parallelism must therefore be assessed against both input supply and synchronization delays.
Faster parallel execution of the draft does not make the remaining producers and Relay supply features at a correspondingly higher rate.
The useful allocation is set by the relative capacities of all three roles.

At 32K, partitions with four Training devices and one to four Relay devices differ by less than a second despite markedly different producer Queuing shares, implying that producer activity alone is an insufficient metric for Relay allocation.
Accordingly, almost all of the 5.2\% aggregate saving in Figure~\ref{fig:eval-resources}(b) comes from using eight Training devices at 8K, rather than fine-tuning Relay at 32K.
The observed difference between R2 and R1 at 32K is only 0.23\,s, leaving little gain to pay for reassignment.
The switching-cost objective in \S\ref{sec:reconfiguration} favors role changes that repay reassignment, while retaining the current partition when alternatives are effectively tied.

\subsection{Long-Running Draft Training}
\label{sec:eval-trace}

\begin{figure}[t]
  \centering
  \includegraphics[width=\columnwidth]{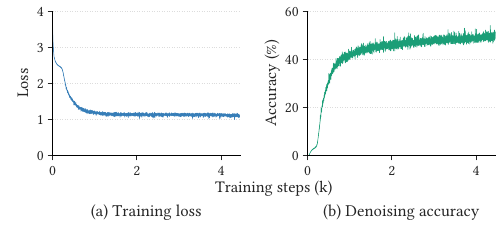}
  \par\vspace{-8pt} 
  \caption{Training loss and denoising accuracy during sustained draft training.}
  \Description{Training loss decreases and denoising accuracy rises during
  sustained draft training.}
  \label{fig:eval-training-trace}
  \vspace{-7pt} 
\end{figure}

We analyze training progress and input packing over a 4,432-step production run with features supplied by a 92B model (Figure~\ref{fig:eval-training-trace}).
Loss approaches a plateau after roughly 1,000 steps, while denoising accuracy continues to improve over the following thousands of steps.
Late-run loss averages 1.116 and denoising accuracy 49.26\%, while mean pack fill over the full run is 95.58\%.
This high fill ratio shows that variable-length records continue to form compact Training inputs throughout the run, connecting \S\ref{sec:planning}'s input organization to sustained draft optimization.

\section{Discussion \& Future Work}
\label{sec:discussion&futurework}

\noindent\textbf{Application scenarios.} Draft updates for new model versions and domain adaptation make feature preparation a recurring cost.
\sys is most useful when record demand can be anticipated and retained features save expensive target execution or slow-storage traffic.
A dedicated Relay then exchanges some compute capacity for a shared supply path; its size should follow job completion time, rather than cache occupancy or producer utilization alone.
Changes to source weights or curricula during training shorten the horizon over which a plan remains valid.
Extending the planner to these jobs requires keeping committed inputs stable while rebuilding future selections to follow the updated sampler.
Retention should track revised reuse counts, freeing space from records whose expected demand has fallen.

\noindent\textbf{On-policy distillation.} DeepSeek-V4.1 continues DSpark training alongside backbone post-training to accelerate RL and on-policy distillation (OPD) rollouts~\cite{deepseekai2026v41}.
Draft-OPD uses feedback on accepted and rejected draft proposals~\cite{lei2026draftopd}, offering an extension toward continuously adapted drafts.
For continuous adaptation, demand would arrive online and the target checkpoint could change.
Relay could retain context-matched features for replay, while the runtime publishes updated drafts for generation.
Feature identity must therefore include the model version, and the planner must revise uncommitted demand as new rollouts arrive.

\noindent\textbf{Data movement in RL.} With dense teacher supervision or auxiliary draft training, data awaiting delivery can fall further behind ongoing policy updates.
More memory absorbs traffic bursts but can also permit longer queues.
A joint controller could bound resident bytes and policy-version lag when admitting rollouts and scheduling transfers.
Moving objective-specific supervision computations to producers could further reduce traffic while preserving the feedback required by the learner.

\section{Related Work}
\label{sec:relatedwork}

\noindent\textbf{Speculative decoding.} Verifying multiple proposals per target pass accelerates inference while preserving the target distribution~\cite{leviathan2023speculative,chen2023sampling}.
Proposal mechanisms span Medusa's multiple heads~\cite{cai2024medusa}, autoregressive proposals in EAGLE variants~\cite{li2024eagle,li2024eagle2,li2025eagle3}, and parallel generation in DFlash and DSpark~\cite{chen2026dflash,cheng2026dspark}.
Feature-based drafts require intermediate outputs from the larger model during training, creating preparation and delivery costs that \sys addresses alongside these algorithmic advances.

\noindent\textbf{Draft training.} DistillSpec~\cite{zhou2024distillspec} and Online Speculative Decoding~\cite{liu2024osd} study training signals and adaptation data; training systems must also decide when to prepare features.
DeepSpec~\cite{deepspec2026} materializes features before training, while vLLM-Spec~\cite{speculators2026} supports offline, online, and hybrid preparation.
SpecForge already decouples producers from trainers and bounds streaming buffers through backpressure~\cite{li2026specforge,specforge2026streaming}.
\sys uses future packed inputs and reuse counts to jointly guide preparation and retention.

\noindent\textbf{Execution and memory management.} AReaL and Laminar use asynchrony to improve training pipelines~\cite{fu2025areal,sheng2026laminar}; DistServe and Mooncake disaggregate serving stages or KV state~\cite{zhong2024distserve,qin2025mooncake}.
Checkmate and Dynamic Tensor Rematerialization trade memory against recomputation~\cite{jain2020checkmate,kirisame2021dtr}, while Pollux and Mist jointly optimize training resources or parallelism and memory strategies~\cite{qiao2021pollux,zhu2025mist}.
\sys applies these concerns to record features reused across packed inputs, whose shared copies remain useful after their producers finish.
One complete input may require several records, while unfinished transfers and required writes delay space reclamation.
Retention determines which future inputs can reuse prepared features; transfer order determines when space becomes available for subsequent operations.
This couples retention and scheduling: saving a reusable record can avoid recomputation while occupying space needed to deliver the next input.

\section{Conclusion}
\label{sec:conclusion}

\sys uses future record demand to coordinate feature preparation, shared retention in an independent HBM Relay, delivery scheduling, and resource allocation.
For Qwen3-8B, feature preparation and draft training complete 40.5--57.6\% sooner than with the fastest baseline.
A 4,432-step production run with a 92B feature producer demonstrates sustained training.




\bibliographystyle{ACM-Reference-Format-citation-order}
\bibliography{sample-base}

\clearpage
\appendix
\section{Supplementary Planning Details}
\label{app:planning-details}

This appendix expands the storage allocation and dataflow scheduling rules in \S\ref{sec:relay} and \S\ref{sec:scheduling}.
Records~$q$, training samples, and rank-local inputs~$b$ retain their distinct meanings from \S\ref{sec:planning}; $M_b$ maps the samples of one input to the source-record feature intervals they require.

\subsection{Storage Allocation}
\label{app:storage-allocation}

For initial placement, $h_q$ is each record's feature allocation size derived from the configured sequence length and tensor format.
The Coordinator orders the known records by decreasing~$f_q$, breaking ties by higher reconstruction cost per byte~$c_q/h_q$.
It scans this order for HBM placement, accepting a record only if~$h_q$ fits the remaining retention budget~$X$.
Records that do not fit are considered for host memory under the same rule with capacity~$Y$.
Both budgets deduct planned transient reservations, runtime reserves, and fixed allocations; HBM retention and transient allocations draw from the same pool.

For each allocation, the Coordinator estimates the Inference$\,{\to}\,$Relay and Relay$\,{\to}\,$Training transfer times from projected link loads.
It chooses the reachable Relay that minimizes the larger of these times, breaking ties by remaining capacity, and updates the load estimates after placement.
Actual response lengths later determine the payload ranges in~$M_b$.
Each record use can be referenced by several manifests when it spans multiple training samples or inputs.

Let $q_1,\ldots,q_n$ be the remaining records in reuse order.
A prefix of length~$k$ retains features in the backing tier, while the suffix retains only complete tokens and reconstructs features through Prefill.
For record~$q$, let~$d_q$ be its projected backing-storage service time, including writes and read-backs, and~$e_q$ its projected reconstruction time over the planned future accesses.
With available backing capacity~$Z$, Eq.~\eqref{eq:ssd_balance} selects an integer prefix to balance the two cumulative service loads.
The first service-time sum increases with~$k$, while the second decreases.
Binary search locates their crossing within the capacity-feasible prefix; the Coordinator compares the adjacent feasible integers, or the capacity boundary when the crossing lies beyond it.
Comparing adjacent integers accounts for indivisible records and minimizes projected path load within the fixed reuse order.

For a divisible-byte approximation with uniform effective per-byte costs, let~$V$ be the remaining allocation volume and let~$B_{\mathrm{store}}$ and~$B_{\mathrm{pf}}$ be effective backing-storage and Prefill throughputs.
These rates incorporate the assumed reuse and amortized writes, rather than denoting peak hardware bandwidth.
Storing~$s$ bytes gives service times $s/B_{\mathrm{store}}$ and $(V-s)/B_{\mathrm{pf}}$; balancing them and applying capacity yields
\begin{equation}
s^*=\min\!\left\{Z,\;
\frac{B_{\mathrm{store}}}{B_{\mathrm{store}}+B_{\mathrm{pf}}}\,V\right\}.
\label{eq:ssd_closedform}
\end{equation}
The discrete allocation uses Eq.~\eqref{eq:ssd_balance} with profiled record costs.
Its output consists of each record's tier, Relay location, and the preparation operations needed by every referencing manifest.

\subsection{MILP Formulation}
\label{app:milp-formulation}

Each round includes up to~$H$ future optimizer steps whose manifests are available, their preparation and transfer tasks, rank-local computation and gradient synchronization, and in-progress work sharing the same resources.
In-progress operations contribute their remaining durations and retain their existing assignments.
Each operation has a start and completion time, and downstream operations wait for all prerequisite data.
Relay$\,{\to}\,$Training transfers are defined per record per input; Inference$\,{\to}\,$Relay transfers are defined per record and read from registered Inference output buffers.
A shared read-back or Prefill is represented once, with all dependent sends linked to its output copy.

For Prefill task~$u$, a binary variable~$x_{ua}$ selects a reachable Inference worker $a\in\mathcal A_u$:
\begin{equation}
\sum_{a\in\mathcal A_u}x_{ua}=1.
\label{eq:prefill_assignment}
\end{equation}
The selected worker determines computation time and the path to the designated Relay.
Inference concurrency includes in-flight Generation and Prefill work.
Host and backing-storage operations use profiled service times and obey storage-device and host--device copy-channel concurrency limits.

For transfer~$e$, the manifest supplies source and destination offsets and byte count~$D_e$; path profiles determine its duration.
Transfers are non-preemptive.
Let~$\mathcal L_e$ contain its bottleneck links, and let binary~$z_{e,j}$ indicate whether it is active in time slot~$j$ of duration~$\Delta$.
Each link~$\ell$ enforces
\begin{equation}
\sum_{e:\,\ell\in\mathcal L_e}z_{e,j}\le1.
\label{eq:link_constraint}
\end{equation}
Start times and durations determine the active slots, allowing transfers on disjoint paths to overlap.
The runtime acquires path permits before transfer and releases them on completion.

Memory occupancy covers both source copies and destination receive allocations.
Inference retains captured or reconstructed features until their Relay transfer completes.
Transient Relay copies occupy HBM from reservation until all related sends and required writes finish; retained copies remain allocated until their planned future uses and outstanding accesses finish.
Training receive space is reserved before delivery and released after the corresponding device computation.
For device~$v$, let~$\mathcal C_v$ contain these allocations, with size~$m_c$ for allocation~$c$ and binary occupancy~$y_{c,j}$ in slot~$j$.
For Relay, $\mathcal C_v$ includes both retained and transient allocations in the shared HBM pool.
Capacity~$K_v$, after model memory and fixed allocations, bounds the live copies in each slot through Eq.~\eqref{eq:planner-core}.
Each occupancy indicator remains one from reservation through the allocation's last required use; existing copies contribute their remaining lifetimes.
Retained copies with planned uses beyond the window remain allocated throughout it.

Input readiness is $R_b=\max_{e\in\mathcal E_b}C_e$.
Together with receive-space availability, prior rank-local computation, and gradient synchronization, these dependencies determine the final optimizer-step completion time~$T_{\mathrm{last}}$.
The primary objective in Eq.~\eqref{eq:planner-core} minimizes~$T_{\mathrm{last}}$.
Among plans tied on this objective, the planner prefers an earlier completion of the last required write to host memory or backing storage.
Such writes remain part of the plan even if they finish after~$T_{\mathrm{last}}$, and their source copies remain allocated until all related writes and sends end.
The solver returns worker assignments, task start times, and occupancy intervals for execution with the manifest's byte ranges.

\subsection{Rolling Solve and Execution}
\label{app:planner-execution}

Generation and Prefill share Inference workers.
After in-flight Generation requests complete, ready Prefill tasks take priority, and remaining capacity serves new Generation in the pre-selected record order.
Before admitting a Generation batch, the runtime reserves space for its worst-case feature outputs and checks that it does not displace near-term Prefill work.
Returned response lengths allow \S\ref{sec:planning} to finalize layouts; deliveries from the preassigned Relay locations then enter the task graph.

Completion events update feature locations, dependency status, and occupancy.
The Coordinator batches nearby events, fixes in-progress operations and committed write queues, and initializes the next solve from the previous feasible plan.
It solves within a time budget~$\tau$ and commits only near-term operations.
If no new feasible solution is available, the runtime continues the previous plan while it remains feasible.
Otherwise, it dispatches dependency-satisfied tasks with reservable compute, source, and destination resources in the order of the earliest Training inputs they unblock.
This fallback retains the same data and lifetime constraints.

Profiled durations guide planning, but actual completion events release memory and transfer resources.
Completion events update occupancy according to the planned lifetimes; resource reconfiguration supplies new capacities and placements for subsequent rounds.
The controlled evaluation in \S\ref{sec:eval-planner} measures solver time separately under its stated termination rule; the rolling time budget above describes runtime operation.

\subsection{Feature-Path Measurements}
\label{app:feature-path-measurements}

Figure~\ref{fig:motivation-preparation} compares reading retained features with reconstructing them through Prefill.
Host, VBS, and HBM transfer times were measured on an Ascend 910C server using 32 sequences per length and three repeats; error bars report the standard deviation of repeat means.
The HBM measurement covers the feature-transfer path rather than peak memory bandwidth.
SSD estimates combine a measured root-filesystem read bandwidth of 5.42\,GB/s from a separate server with downstream transfer overhead measured on the Ascend server.
The 16-worker Prefill estimate assumes ideal linear throughput scaling from one worker.
Panel~(b) divides each read time by this amortized preparation time; ratios above one favor Prefill ($1\mathrm K=1{,}024$ tokens).

\section{Resource Partitioning Details}
\label{app:resource-partitioning}

This appendix derives the startup reserve in \S\ref{sec:reconfiguration}, explains partition comparison and switching, and documents the estimate in Figure~\ref{fig:motivation-acceptance}.

\subsection{Sizing the Startup Reserve}
\label{app:training-startup}

For records awaiting responses, first-occurrence deduplication of the pre-selected sequence gives the ordered list~$q_1,\ldots,q_m$.
The figure's \emph{Ready prefix}, denoted~$Q_0$, counts consecutive completed records from the beginning of this list; repeated selections refer to the same position.
An out-of-order completion extends this prefix only after earlier gaps close.
Completed records supply tokens and actual lengths; feature availability follows the storage and delivery plans of \S\ref{sec:relay} and \S\ref{sec:scheduling}.

For a candidate partition, $G(t)$ projects additional completed prefix records by time~$t$ after startup, and $C(t)$ is the largest list position needed by projected Training through~$t$.
The initial reserve and additional supply must cover this demand: $Q_0+G(t)\ge C(t)$.
Taking the largest deficit over the remaining Generation interval~$T_G$ and rounding up to whole records yields Eq.~\eqref{eq:startup}.
The supply projection includes Inference time assigned to Prefill during overlap.
As returned lengths finalize input layouts, the Coordinator updates demand, supply, and the threshold.
Launch requires $Q_0\ge Q_{\mathrm{start}}$, ready first inputs on all Training ranks, and initialized worker roles.

\subsection{Comparing and Applying Partitions}

The Coordinator compares partitions at Training startup, Generation completion, and sequence-length transitions.
The index~$e$ in Eq.~\eqref{eq:reconfig_cost} denotes any of these events; worker counts remain fixed between them.
Candidates share future record selections, global batch size, and update rules; uncommitted inputs are repacked for each candidate's Training count.
Models must fit their parallel groups, and Relay capacity must accommodate both retained copies and transient buffers.
Re-evaluating placement and reconstruction under \S\ref{sec:relay}, then applying \S\ref{sec:scheduling}'s dependencies, yields $\widehat{T}_e(\Theta)$ for the same workload with overlapping operations.
This includes compute capacity displaced by Relay and additional read-back or reconstruction when Relay shrinks.

In Eq.~\eqref{eq:reconfig_cost}, $C_{\mathrm{sw}}$ counts additional delay beyond the work already included in $\widehat{T}_e$; retaining the current partition has zero switching cost.
A projected execution saving must therefore exceed the draining, state-redistribution, and restart cost.
The independent fixed-configuration runs in \S\ref{sec:eval-resources} measure these resource tradeoffs; their stage-wise totals compare execution times before additional switching cost.

To apply a new partition, the Coordinator stops new assignments to outgoing workers and lets their pending operations finish.
If Training is active, it saves its model, optimizer state, and progress at an optimizer-step boundary, then resumes under the new partition.
Outgoing Relay workers complete required deliveries and writes; future accesses use surviving copies or reconstruction from saved tokens.
After role initialization, input, placement, and scheduling plans are refreshed, and observed throughput updates the profiles.

\subsection{Estimating Decode Speedup}
\label{app:draft-throughput}

Let~$a$ be the logged mean accepted draft-token count per verification; adding the verification round's extra token gives an estimated $a+1$ output tokens.
Dividing autoregressive time per token by speculative time per output token yields Eq.~\eqref{eq:draft-speedup-estimate}; Figure~\ref{fig:motivation-acceptance} holds these round costs fixed.
For this estimate, a separate Qwen3-8B reference calibration at 8K context and batch size eight sets $t_{\mathrm{AR}}/t_{\mathrm{spec}}\approx0.832$, giving $S(a)\approx0.832(a+1)$.

The curve combines a two-layer draft's training acceptance trace with a separate five-layer draft timing calibration to show the speedup trend at fixed round cost.
The dark curve uses an exponential moving average with a 200-optimizer-step half-life; the faint trace retains unsmoothed estimates.
The reference calibration covers decoding rounds; partition decisions use profiled generation throughput, including proposal, verification, feature capture, and publication.

\section{Implementation and Measurement Details}
\label{app:implementation-evaluation}

For the openPangu2-92B production configuration~\cite{openpangu2026flash}, six captured layers of hidden width 2,560 produce 30,720 bytes per token in BF16, or 960\,MiB for a full 32K input.
Buffers transition through free, reserved, published, and leased states; the reference configuration looks ahead eight microsteps and supplies one receive buffer per Training worker.
Capacities and worker counts are configurable; in the Qwen3-8B benchmarks, each Inference actor uses one device with TP=1, DP=1, graph execution, chunked prefill, and capture batch four.

DeepSpec prepares its cache before DP=16 training; its 100-step estimate includes cache preparation, the ten-step launcher, and 90 additional steps at the measured mean for steps 2--10.
vLLM-Spec runs 50-step jobs at global batch size 16 under 8/8 and 12/4 Inference/Training splits; the faster 8/8 split is reported.
Its 100-step estimate is \mbox{$T_{100}=T_{50}+50\bar t_{5:49}$}, preserving measured launch, validation, and save costs.
Timing follows each native workflow boundary; hardware measurements come from individual completed runs, and OOM denotes a failed tested configuration.

\sys averages cumulative counters across Training devices: Computing covers execution, while Wait \& overhead includes data waiting, synchronization, and loop residual.
Outside loop is completion time minus the mean Training window, covering setup, any cache preparation, finalization, and uninstrumented time.
Baseline profiles retain their native scopes; these durations are not summed across devices.

The prompt-only panel in Figure~\ref{fig:eval-e2e} adds the same Generation term to each prompt--response workflow: $T_{\mathrm{PO}}=T_{\mathrm{PR}}+T_G$.
A separate 500-request measurement on 16 Inference devices sustains approximately 3,237.3 output tokens/s.
The additive projection contributes 245.6, 498.7, and 1,004.8\,s per 100 samples at 8K, 16K, and 32K.
In panel~(c), \sysabbr{}-T8, \sysabbr{}-T4, and \sysabbr{}-T2 denote I7/R1/T8, I10/R2/T4, and I6/R8/T2, respectively.
vLLM-Spec's Computing includes distributed data-parallel time, DeepSpec's Wait \& overhead includes non-device-stream time, and Figure~\ref{fig:eval-relay}'s Other covers idle, startup/shutdown, and unclassified time.

The scheduling simulation gives FIFO, SPT, TIP, and MILP identical samples, manifests, placements, and resources.
The workload uses DP=4, GBS=512, 24,576 feature bytes per token, and Training/Prefill costs of 50/100\,$\mu$s per token.
Each path has 25\,GB/s network and host transfers and a shared non-preemptive 275\,MB/s storage channel, with mixed $0.3L$--$0.5L$, length-$L$, and reused-HBM samples.
The cross-length comparison covers 64 optimizer steps (32,768 packed inputs), includes common preparation and exposed planning time, and scales transient capacity with sequence length.

Figure~\ref{fig:planner-sensitivity} uses 8K inputs, 20 logarithmically spaced points per axis, and three paired seeds; lines show means and bands show sample standard deviations.
The capacity sweep fixes storage bandwidth at 275\,MB/s; the bandwidth sweep fixes free transient HBM at 96\,MiB.
Both start after feature preparation, excluding the common 9.935\,s Prefill; MILP solves to a 1\% gap without a time limit.
Single-threaded HiGHS 1.15.1~\cite{huangfu2018highs} on a Xeon Platinum 8558 takes at most 2.30\,s per sweep solve and 8.5\,s over the full 64-step 8K job.
Planning pauses dispatch while Training continues; completion times include only the exposed planning cost that delays execution.

Figure~\ref{fig:eval-resources}(b) sums independently measured fixed-partition runs across lengths; these totals exclude online switching delays.
Table~\ref{tab:relay-training} reports I7/R1/T8; its prefetch hit measures input readiness rather than retained-feature cache hits.
Figure~\ref{fig:eval-training-trace} uses every logged point of the contiguous 4,432-step run, without smoothing or concatenating resumed runs.
The target is openPangu2-92B~\cite{openpangu2026flash}, the draft a 756.7M-parameter diffusion-MTP model, and the training sequences are 32K.
The late-run loss and accuracy reported in \S\ref{sec:eval-trace} are means over the final 100 steps; pack fill is averaged over the full run.

\end{document}